\documentclass[pdflatex,sn-mathphys-num]{sn-jnl}

\usepackage{graphicx}%
\usepackage{multirow}%
\usepackage{amsmath,amssymb,amsfonts}%
\usepackage{amsthm}%
\usepackage{mathrsfs}%
\usepackage[title]{appendix}%
\usepackage{xcolor}%
\usepackage{textcomp}%
\usepackage{manyfoot}%
\usepackage{booktabs}%
\usepackage{algorithm}%
\usepackage{algorithmicx}%
\usepackage{algpseudocode}%
\usepackage{listings}%

\theoremstyle{thmstyleone}%
\theoremstyle{thmstyletwo}%

\theoremstyle{thmstylethree}%

\begin{document}

\title[Clifford Convolutions for Optical Flow Estimation]{Clifford Convolutions for Optical Flow Estimation}


\author[1]{\fnm{Kirill} \sur{Reshin}}

\author[2]{\fnm{Roman} \sur{Gavrilenko}}

\author*[1]{\fnm{Maxim} \sur{Beketov}}\email{maxbeketov@outlook.com}

\affil*[1]{\orgname{HSE University}, \orgaddress{\street{Pokrovsky Boulevard, 11}, \city{Moscow}, \postcode{109028}, \country{Russia}}}

\affil[2]{\orgname{University of Lausanne}, \orgaddress{\street{Unicentre}, \city{Lausanne}, \postcode{CH-1015}, \country{Switzerland}}}



\abstract{Optical flow estimation -- prediction of apparent motion of objects in a visual scene -- is one of the core problems in computer vision, with applications ranging from robotics and self-driving to frame rendering in computer graphics. Compared to classical numerical approaches, deep learning models allow to solve it with the same, if not higher, accuracy, and requiring less computational resources at inference time -- yet still leaving room for improvement. Motivated by the fact that optical flow is, mathematically, a vector field, we propose to incorporate recently introduced Clifford convolutional layers into such deep learning models, realizing this for FlowNet architecture, calling this modification ClifFlowNet. Clifford layers operate with variables in a Clifford algebra, an algebraic structure uniting scalar, vector, and polyvector (bivector in 2D case) fields, with deep physical meaning -- it was shown that models with such Clifford layers significantly outperform their non-Clifford counterparts in predicting vector fields (of e.g. wind) from observations of scalar fields (e.g. atmospheric pressure). We report that ClifFlowNet noticeably outperforms vanilla FlowNet (with comparable number of parameters) on standard optical flow estimation benchmarks: MPI-Sintel, KITTI and FlyingChairs.}




\maketitle

\section{Introduction}

Optical flow (OF), introduced by Gibson in 1950 \citep{gibson1950perception, niehorster2021optic}, is the pattern of apparent motion of objects in a visual scene due to its motion relative to the observer. Optical flow estimation \citep{horn1981determining,beauchemin1995computation,fleet2006optical,torralba2024foundations} is one of the core problems in computer vision (CV), with numerous applications \citep{o2005optical,guney2018optical}: e.g. in self-driving \citep{shen2023optical}, and navigation in robotics in general \citep{chao2014survey}; moving object detection \citep{agarwal2016review} and segmentation in video \citep{anthwal2019overview,cheng2017segflow}; super-resolution \citep{tu2022optical} and frame generation in computer graphics \citep{dlss4}. Not to mention the role of OF in the neuroscience of biological vision \citep{koenderink1986optic,lee1980optic}. 

In present work we propose to modify existing deep learning (DL) models for OF estimation (in particular, FlowNet \citep{dosovitskiy2015flownet}) -- with convolution layers operating in Clifford algebras.

\subsection{Optical Flow Estimation}

For a comprehensive review of approaches to OF estimation, see \citep{fortun2015optical,savian2020optical,shah2021traditional,alfarano2024estimating}. We provide a brief summary below.

Variational methods have long been the dominant approach to OF estimation, starting with the seminal work of Horn and Schunck \citep{horn1981determining}, and improving over the years \citep{brox2004high, sun2010secrets}. Recent work has focused on handling large displacements, integrating combinatorial matching into variational approaches \citep{brox2011large, weinzaepfel2013deepflow}. DeepFlow \citep{weinzaepfel2013deepflow} is particularly relevant to present work as it aggregates features in a fine-to-coarse manner using sparse convolutions and max-pooling. However, it does not incorporate learning end-to-end, relying on manually tuned parameters. Later work such as EpicFlow \citep{revaud2015epicflow} emphasized high-quality sparse matching, refining the flow using interpolation techniques while preserving image boundaries. Unlike these approaches, our method employs deep learning without requiring handcrafted feature aggregation or matching.

Several studies have explored machine learning techniques for OF. Sun et al. \citep{sun2010secrets} analyzed statistical properties of OF fields and trained Gaussian scale mixtures for regularization. Rosenbaum et al. \citep{rosenbaum2013local} modeled local flow statistics using Gaussian mixture models, Black et al. \citep{black1997learning} computed the principal components of OF fields and estimated flow using a linear combination of these basis flows. Other approaches have involved trained classifiers for motion estimation \citep{kennedy2015optical} and occlusion detection \citep{leordeanu2013sparse}. 

There was also work on unsupervised learning for disparity and motion estimation using neural networks. These methods typically employ multiplicative interactions to capture the relationships between image pairs. Taylor et al. \citep{taylor2010convolutional} introduced a factored gated restricted Boltzmann machine for learning spatio-temporal representations, Konda and Memisevic \citep{konda2013unsupervised} proposed a synchrony autoencoder for motion learning. Although these approaches have shown promise in controlled environments, they do not match the performance of modern supervised deep learning methods on real-world video sequences.

\subsubsection{Deep Learning for Optical Flow}
The advent of deep learning (DL) has revolutionized OF estimation. Dosovitskiy et al. \citep{dosovitskiy2015flownet} introduced FlowNet, the first deep convolutional neural network (CNN) designed to estimate OF end-to-end. FlowNet architecture follows an encoder-decoder structure, where an image pair is processed through successive convolutional layers to predict dense flow fields. This approach demonstrated that deep networks could effectively learn motion patterns from large-scale datasets. Subsequent work such as FlowNet2 \citep{ilg2017flownet} improved upon the original model by introducing stacked architectures and warping techniques.

Other deep learning-based methods for optical flow include e.g. PWC-Net \citep{sun2018pwc}, which introduced feature pyramids, warping, and cost volume computation for improved efficiency, and RAFT \citep{teed2020raft}, which achieved state-of-the-art performance through iterative flow refinement.

\subsection{Clifford Algebras in Machine Learning}
Clifford algebras (CAs), also called geometric algebras, introduced by William K. Clifford (1845-1879), are a fundamental concept in geometry, allowing to describe various transformations of spaces: such as reflections, rotations, translations -- thus generalizing complex numbers, quaternions, and other algebraic structures -- having had profound impact on many fields of physics.

CAs were widely used in computing, in particular in machine learning (ML) and computer vision (CV) \citep{ebling2003clifford,rodriguez2008action,kahlow_2020_3902405,spellings2021geometric,vieira2022clifford,hu2023color,ghezzi2024cliffphys}. CA-valued neural networks (NNs) are not new: soon after NNs with operating in complex numbers were introduced at least in the 90s \citep{little1990generalization,georgiou1992complex}, NNs in the Clifford domain followed \citep{pearson1994neural,bayro1997geometric,buchholz2001introduction,bayro2001geometric,buchholz2008clifford}. Recently, more NNs operating in more general algebras were proposed \citep{hoffmann2020algebranets}.

Our work was particularly inspired by the proposal of \citet{brandstetter2022clifford,ruhe2023geometric} to use Clifford layers for NNs modeling physical systems obeying certain partial differential equations (PDEs) -- particularly in problems of predicting vector fields (VF) from observations of scalar field (SF) values, as in aero- or hydrodynamics: e.g. predicting a VF of wind given a SF of atmospheric pressure. When such fields are implicitly related via some PDE in their evolution, Clifford NNs promise to provide a more appropriate, geometrically-informed, algebraic structure to operate with such data, instead of e.g. predicting components of a VF as if they were independent variables. For a sequence of grayscale images of intensity given by function $I(x,y,t)$ of pixel at position $(x,y)$ at time $t$, the vector field of optical flow $\textrm{OF}=(\textrm{OF}_x,\textrm{OF}_y)$ obeys:
\begin{equation}
    \frac{\partial I}{\partial t}+(\textrm{grad}\,I,\textrm{OF})=0
    \label{eq:intro-continuity-equation}
\end{equation}
-- if the brightness constancy assumption holds: i.e. the brightness of all objects within the image scene does not change with time, so intensity of pixels displaying those only changes due to their displacement relative to the observer. 

Equation \eqref{eq:intro-continuity-equation} is of type of continuity equations, appearing in aero- and hydrodynamics (and other areas of physics), so we were guided by the intuition that since Clifford NNs are successful at modeling such physical media, using them in OF estimation should provide some effect. Although, in practice, the brightness constancy assumption rarely holds exactly -- but this provides more reasons for NN-based solutions, since non-ML numerical approaches following the classical Horn-Schunck \citep{horn1981determining} method, often rely on this assumption. Interestingly, even without NNs, the language of Clifford algebras allows for some analytic results \citep{streeter2001direct} in estimating OF in the sense of Horn-Schunk variational problem. 

Very recently, it was proposed to use Clifford layers in a denoising diffusion vision model (DDVM) for OF estimation \citep{pepe2025geometric}, with very promising results -- which we also find very inspiring. Our proposed approach is simpler in that it doesn't use diffusion techniques, only convolutions, which theoretically promises an advantage in inference time, critical in real-world applications.

\section{Proposed Method}

Our contributions are summarized as follows:
\begin{itemize}
    \item \textbf{Integration of Clifford Neural Layers into FlowNet:} We implement Clifford Convolutional Layers within the FlowNet \citep{dosovitskiy2015flownet} architecture, calling our modification ClifFlowNet.
    \item \textbf{Experimental Validation:} We evaluate the performance of ClifFlowNet compared to the original FlowNet on standard optical flow estimation benchmarks: FlyingChairs \citep{dosovitskiy2015flownet}, KITTI \citep{KITTI-1,KITTI-2} and MPI Sintel \citep{SINTEL}.
\end{itemize}

\subsection{Integrating Clifford Layers into FlowNet}

\subsubsection{FlowNet Architecture Overview}
FlowNet \citep{dosovitskiy2015flownet} is a convolutional neural network (CNN) that pioneered OF estimation with DL: for the first time OF was inferred end-to-end, by processing pairs of consecutive images to predict the displacement field. The original FlowNet has two variants:
\begin{itemize}
    \item \textbf{FlowNetS (Simple):} a simple encoder-decoder structure to directly estimate OF from concatenated images.
    \item \textbf{FlowNetC (Correlation):} incorporates a layer explicitly calculating correlation between two images processed by first 3 convolutional layers.
\end{itemize}
We've incorporated Clifford conv. layers into both types, as well as implementing a correlation layer for the C variant.

\subsubsection{Clifford Convolutions}
In our work we only consider Clifford algebras (CAs) over 2D vector spaces, seeing the 2D Euclidean plane of the image as such. If in this plane $e_x\!=\!e_1$ and $e_y\!=\!e_2$ are the unit vectors along the horizontal and the vertical coordinate axes, then a CA is a vector space spanned by 4 elements, $\{1,e_1,e_2,e_1e_2\}$, for which a product is defined, which is $e_1 e_2=-e_2e_1$ -- anti-commutative, and such that $e_i$-s square depends on the signature of CA, for which we've only considered:
\begin{itemize}
    \item signature $(2,0)$: $e_1^2=e_2^2=+1$,
    \item signature $(1,1)$: $e_1^2=+1,~e_2^2=-1$.
\end{itemize}
In fact, these two variants $\textrm{Cl}_{2,0}(\mathbb{R})$ and $\textrm{Cl}_{1,1}(\mathbb{R})$ are both isomorphic to split-quaternions, and thus should theoretically provide similar results. Experimenting with other signatures is matter of our further research.

If one views the image as a plane discretized into a square grid, with a CA-valued function on this grid, the subspaces of CA can be interpreted as:
\begin{itemize}
    \item span of 1 = scalar fields,
    \item span of $\{e_1,e_2\}$ = vector fields,
    \item span of $e_1e_2$ = bivector (= pseudoscalar) fields.
\end{itemize}
The pseudoscalar $e_1e_2$ can be seen as an oriented unit area element -- if either one of the axes is flipped, $e_1\!\to\!-e_1$ or $e_2\!\to\!-e_2$, then $e_1e_2$ flips its sign. If both axes are flipped, any vector (linear combination of $e_1$ and $e_2$) flips its sign, but the pseudoscalar retains its sign.

It makes sense to treat the image itself as a scalar field: if the image is grayscale -- then it is one scalar field of intensity in the image plane that depends on time; if the image is in color, e.g. in RGB color space -- then there are 3 scalar fields of the colors' intensities. 

The four subspaces of the above described CAs -- spans of $1,e_1,e_2$ and $e_1e_2$ -- are called blades, enumerated $0,1,2,3$ respectively. These are basically separate channels of signal, but ones connected via the Clifford algebra product. 

In present work, we only consider Clifford convolutional layers, while Clifford Fourier layers can also be defined with Clifford Fourier transform. We've decided not to incorporate such in our model, as Fourier layers are mostly useful to capture long-range correlations in the signal, while one expects mostly local correlations in OF. 

Clifford convolution is defined quite straightforwardly. Input array of a signal with $c_{in}$ channels can be seen as a function $f:\mathbb{Z}^2\to\mathbb{R}^{c_{in}}$ on the square grid $\mathbb{Z}^2$ of pixels, which can be convolved with filters $w_i:\mathbb{Z}^2\to\mathbb{R}^{c_{in}}$ as:
\begin{equation}
    [f*w^i](x)=\sum_{y\in\mathbb{Z}^2}\sum_{j=1}^{c_{in}}f^j(y)\,w^{i,j}(y-x).
    \label{eq:convolution}
\end{equation}
This standard convolution is generalized to Clifford convolution by just replacing the product of $f$ and $w$ with Clifford product, thus the result is also an element of the same CA.

\subsubsection{Clifford Layers in FlowNet}
We thus incorporate Clifford conv. layers into FlowNet by just replacing all convolutions with their Clifford versions, calling such modification ClifFlowNet. It is important to describe how the input signal is input to the first layer. 

Input signal is a pair of image frames, each with 3 color channels. The intensity of each color $I_c$ is treated as a scalar field, so the blades are populated as follows:
\begin{itemize}
    \item blade 0 (spanned by $1$): $I_c$ -- intensity of color $c$,
    \item blade 1 (spanned by $e_1=e_x$): $\partial_x I_c$,
    \item blade 2 (spanned by $e_2=e_y$): $\partial_y I_c$,
\end{itemize}
where by derivatives we mean their standard finite difference approximations, obtained with the Sobel filter. So the observed gradient of intensity, $\textrm{grad}\,I_c=(\partial_xI_c,\partial_yI_c)$, is naturally seen as a vector field $e_x\partial_xI_c+e_y\partial_yI_c$.

Geometrically, the image lives on a rectangular grid: pixels are 0-dimensional nodes carrying a scalar (0-form) $I_c$; the gradient components are 1-forms on the directed edges of the grid. The third blade corresponds to the pseudoscalar, which is naturally associated with 2-dimensional cells -- the oriented squares (faces) of the grid. A pseudoscalar changes sign under reflection of either axis, and should depend on the field at all four vertices of the cell. Using compass notation for the four corners of a cell -- SW, SE, NW, NE (south-west, south-east, north-west, north-east) -- we experimented with the following options for the 3rd blade:
\begin{itemize}
    \item $\sqrt{(\partial_xI_c)^2+(\partial_yI_c)^2}$ magnitude of intensity gradient,
    \item grid Laplacian of intensity,
    \item \textbf{helicity:} the cross-wise combination $(f_{\mathrm{NW}}+f_{\mathrm{SE}})-(f_{\mathrm{NE}}+f_{\mathrm{SW}})$, i.e.\ discrete convolution with kernel $[[+1,-1],[-1,+1]]$. This can be viewed as a discrete circulation of the intensity field along the contour of the cell; it is analogous to hydrodynamical helicity and has a clear sign when intensity varies monotonically along the contour.
    \item \textbf{multiplicative helicity:} $(f_{\mathrm{NW}}\cdot f_{\mathrm{SE}})-(f_{\mathrm{NE}}\cdot f_{\mathrm{SW}})$. Replacing sums by products yields a nonlinear function of intensities; products of the field at different points resemble correlation-like quantities (as in lattice field theory). We include it as an alternative encoding of the cell.
    \item simply zero values.
\end{itemize}
Of these options, only helicity is a true 2D pseudoscalar; the grid of cells is one step smaller per dimension than the grid of nodes, and we pad boundary values with zeros. Interestingly, helicity did not always provide the best result in our testing. As mentioned, we experimented with Clifford algebra signatures of $(2,0)$ and $(1,1)$, which sets the signs in Clifford product.

Due to lack of native Clifford transposed convolutions, we implemented custom upsampling: each blade is upsampled independently, followed by a standard Clifford convolution with stride 1. This preserves multivector structure while expanding spatial resolution in decoder blocks. We also implemented the correlation layer of FlowNetC in a Clifford-compatible way, computing correlation independently for each blade, followed by concatenation. 

Lastly, the components of the optical flow predicted by the model are read from the 1st and 2nd blades of its last layer, as one would naturally do for a vector field.

\subsubsection{Training details}
If implemented as is, Clifford modification brings a 4-fold increase in the number of model parameters. So, to allow for a fair comparison, we developed lighter versions of FlowNet, referring to them as FlowNetS Small and FlowNetC Small.

We use Adam optimizer \citep{kingma2014adam} with $\beta_1 = 0.9$ and $\beta_2 = 0.999$. We start with learning rate $\lambda = 10^{-4}$ and then divide it by 2 on epochs \# 162, 192 and 222; the overall number of epochs was set to 300 for all experiments. With FlowNetC authors of the FlowNet paper \citep{dosovitskiy2015flownet} observed exploding gradients with $\lambda =10^{-4}$. To mitigate this, we start by training with a very low learning rate $\lambda = 10^{-6}$, slowly increasing it to reach $\lambda = 10^{-4}$ after 5 epochs and then follow the schedule described above. This technique is called Step LR with Warmup. To monitor overfitting during training, we split each dataset into training and validation sets with a $90\%$ to $10\%$ split.

\section{Experimental Results}
Our experiments demonstrate that Clifford modifications consistently outperform their vanilla FlowNet counterparts across all standard benchmarks. We evaluated models on FlyingChairs, KITTI, and MPI-Sintel (Clean and Final) using the average endpoint error (EPE) metric.

\subsubsection{Architectures and compute parity}
We consider four base architectures: \textbf{FlowNetS} (simple), \textbf{FlowNetC} (correlation), \textbf{FlowNetSS1} (simple small), and \textbf{FlowNetCS} (correlation small). Each architecture can be run in a vanilla (Euclidean) or Clifford version; the Clifford variant of FlowNetS is denoted ClifFlowNetS, and similarly for the others. The ``simple'' and ``correlation'' designations refer to the encoder: FlowNetS uses a single stream of concatenated input frames, while FlowNetC adds a correlation layer between two encoder streams. The ``small'' versions (FlowNetSS1 and FlowNetCS) use fewer intermediate channels and layers; they were introduced so that the corresponding Clifford models (ClifFlowNetSS1 and ClifFlowNetCS) have a number of parameters comparable to the vanilla FlowNetS and FlowNetC, enabling a fair comparison without the Clifford version being disproportionately larger. Table~\ref{tab:parity} reports the number of parameters (Params), floating-point operations (FLOPs), and inference runtime for all eight configurations (four architectures $\times$ vanilla/Clifford).

\begin{table}[h]
\centering
\small
\setlength{\tabcolsep}{4pt}
\begin{tabular}{lccc}
\hline
\textbf{Model} & \textbf{Params (M)} & \textbf{FLOPs (G)} & \textbf{Runtime (ms)} \\
\hline
FlowNetS       & 38.68 & 53.45 & $4.65 \pm 0.13$ \\
ClifFlowNetS   & 129.15 & 0.06 & $93.52 \pm 0.56$ \\
FlowNetC       & 39.18 & 66.68 & $6.76 \pm 0.02$ \\
ClifFlowNetC   & 131.15 & 0.06 & $131.25 \pm 0.6$ \\
FlowNetSS1     & 13.64 & 25.61 & $2.39 \pm 0.01$ \\
ClifFlowNetSS1 & 39.78 & 0.04 & $45.7 \pm 0.19$ \\
FlowNetCS      & 13.59 & 31.72 & $3.83 \pm 0.01$ \\
ClifFlowNetCS  & 39.57 & 0.04 & $70.81 \pm 0.51$ \\
\hline
\end{tabular}
\vspace{0.5em}
\caption{Compute parity: parameters (M), FLOPs (G), and inference runtime (ms, mean $\pm$ std) for vanilla and Clifford variants of each architecture.}
\label{tab:parity}
\end{table}

\subsubsection{Endpoint error on validation}
Table~\ref{tab:epe_full} below reports EPE on the full validation sets. Table~\ref{tab:epe_ablation} gives the EPE matrix (variants $\times$ datasets) on the same 50 subsamples per dataset (13 for KITTI) as used in the statistical significance tests below, so that paired comparisons are well-defined.

\begin{table}[h]
\centering
\scriptsize
\setlength{\tabcolsep}{3pt}
\renewcommand{\arraystretch}{1.05}
\resizebox{\linewidth}{!}{%
\begin{tabular}{|l|c|c|c|c|c|c|c|c|c|}
\hline
\textbf{Dataset} & \textbf{FNS} & \textbf{FNC} & \textbf{CM} & \textbf{CL} & \textbf{CZ} & \textbf{C11} & \textbf{CC} & \textbf{CH} & \textbf{CMH} \\
\hline
FlyingChairs     & 2.53 & 2.39 & 2.31 & --   & --   & --   & \textbf{1.89} & 2.32 & --   \\
KITTI            & 8.08 & 8.14 & 7.01 & 7.54 & 7.51 & 8.06 & \textbf{6.55} & 7.89 & 8.09  \\
Sintel Clean     & 7.32 & 7.39 & 6.55 & 6.58 & 6.63 & 6.66 & \textbf{6.02} & 6.37 & 6.39 \\
Sintel Final     & 5.91 & 6.19 & 5.55 & 5.71 & 5.55 & 5.51 & 5.43 & \textbf{5.29} & 5.39 \\
\hline
\end{tabular}%
}
\vspace{0.5em}
\caption{Average endpoint error (EPE) on standard benchmarks. Clifford-based models consistently improve upon baselines; the best result on Sintel Final is achieved with helicity-encoded Clifford input.}
\label{tab:epe_full}
\begin{minipage}{\linewidth}
\scriptsize
\textbf{FNS}: FlowNetS\\
\textbf{FNC}: FlowNetC\\
\textbf{CM}: Gradient magnitude in the 4th blade. \\
\textbf{CL}: Laplacian of intensity in the 4th blade. \\
\textbf{CZ}: 4th blade set to zero. \\
\textbf{C11}: Clifford algebra with signature \( Cl(1,1) \). \\
\textbf{CC}: Clifford-compatible correlation layer (FlowNetC variant). \\
\textbf{CH}: Encoded helicity as the 4th blade. \\
\textbf{CMH}: Encoded multiplicate helicity as the 4th blade.
\end{minipage}
\end{table}

\begin{table}[h]
\centering
\small
\setlength{\tabcolsep}{4pt}
\begin{tabular}{l|cccc}
\hline
\textbf{Variant} & \textbf{FlyingChairs} & \textbf{KITTI} & \textbf{Sintel Clean} & \textbf{Sintel Final} \\
\hline
FlowNetS & 2.174 & 24.473 & 4.786 & 5.150 \\
FlowNetC & 2.126 & 25.770 & 4.686 & 5.334 \\
ClifFlowNetSS1 Magnitude & 2.051 & 25.053 & 4.374 & 5.015 \\
ClifFlowNetSS1 Helicity & 2.009 & 25.502 & 4.630 & \textbf{4.494} \\
ClifFlowNetSS1 MultHelicity & -- & \textbf{22.828} & 4.337 & 4.759 \\
ClifFlowNetSS1 Laplacian & -- & 23.852 & 4.543 & 4.951 \\
ClifFlowNetSS1 Zeros & -- & 24.055 & 4.621 & 4.754 \\
ClifFlowNetSS1 Cl(1,1) & -- & 24.715 & 4.628 & 4.833 \\
ClifFlowNetCS & \textbf{1.675} & 27.090 & \textbf{4.122} & 4.693 \\
\hline
\end{tabular}
\vspace{0.5em}
\caption{EPE (ablation) on the same 50 subsamples per dataset (13 for KITTI) as in Table~\ref{tab:stats}; -- indicates no checkpoint for that dataset.}
\label{tab:epe_ablation}
\end{table}

\subsubsection{Statistical significance of the improvement}
To assess whether the observed gains of Clifford over vanilla models are statistically significant, we run \textbf{Wilcoxon signed-rank test} \citep{wilcoxon1945individual}, a non-parametric paired test for the null hypothesis that the median of the paired differences is zero.

Let \((X_i, Y_i)\), \(i = 1, \ldots, n\), be paired observations (e.g., EPE of the vanilla model and EPE of the Clifford model on the \(i\)-th sample). Define \(D_i = X_i - Y_i\) and let \(R_i\) denote the rank of \(|D_i|\) among \(|D_1|, \ldots, |D_n|\), with ties receiving the average rank. The \textbf{signed-rank statistic} is
\begin{equation}
W^+ = \sum_{i \colon D_i > 0} R_i.
\end{equation}
Under the null hypothesis that the distribution of \(D_i\) is symmetric about zero, \(W^+\) has a known null distribution (tabulable or approximated by a normal for large \(n\)). The two-sided \(p\)-value is \(P(|W^+ - \mathbb{E}_0[W^+]| \geq |w^+ - \mathbb{E}_0[W^+]|)\), where \(w^+\) is the observed value. We use the two-sided alternative so that we reject the null when Clifford is either significantly better or worse than vanilla. The Wilcoxon test does not assume normality of the differences and is appropriate when the sample size is moderate and the distribution of EPE differences may be non-normal, which is typical for per-sample errors in vision tasks.

We compare FlowNetS with each ClifFlowNetSS1 variant (Magnitude, Helicity, MultHelicity, Laplacian, Zeros, Cl(1,1)) and FlowNetC with ClifFlowNetCS on each dataset. For every pair we collect per-sample EPE on the same 50 validation samples (13 for KITTI), compute the signed-rank statistic, and report the \(p\)-value and the mean difference \(\overline{X} - \overline{Y}\) (positive when vanilla has higher EPE). Table~\ref{tab:stats} summarizes the results.

\begin{table}[h]
\centering
\footnotesize
\setlength{\tabcolsep}{3pt}
\begin{tabular}{lllrrrrr}
\hline
vanilla & Clifford & dataset & $n$ & mean\_v & mean\_c & diff & $p$ \\
\hline
FlowNetS & ClifFlowNetSS1 Magnitude & Sintel Final & 50 & 5.15 & 5.02 & 0.13 & 0.0000 \\
FlowNetS & ClifFlowNetSS1 Magnitude & Sintel Clean & 50 & 4.79 & 4.37 & 0.41 & 0.0000 \\
FlowNetS & ClifFlowNetSS1 Magnitude & FlyingChairs & 50 & 2.17 & 2.05 & 0.12 & 0.0005 \\
FlowNetS & ClifFlowNetSS1 Magnitude & KITTI & 13 & 24.47 & 25.05 & $-$0.58 & 0.45 \\
FlowNetS & ClifFlowNetSS1 Helicity & Sintel Final & 50 & 5.15 & 4.49 & 0.66 & 0.0000 \\
FlowNetS & ClifFlowNetSS1 Helicity & Sintel Clean & 50 & 4.79 & 4.63 & 0.16 & 0.0000 \\
FlowNetS & ClifFlowNetSS1 Helicity & FlyingChairs & 50 & 2.17 & 2.01 & 0.17 & 0.0002 \\
FlowNetS & ClifFlowNetSS1 Helicity & KITTI & 13 & 24.47 & 25.50 & $-$1.03 & 0.06 \\
FlowNetS & ClifFlowNetSS1 MultHelicity & Sintel Final & 50 & 5.15 & 4.76 & 0.39 & 0.0000 \\
FlowNetS & ClifFlowNetSS1 MultHelicity & Sintel Clean & 50 & 4.79 & 4.34 & 0.45 & 0.0000 \\
FlowNetS & ClifFlowNetSS1 MultHelicity & KITTI & 13 & 24.47 & 22.83 & 1.64 & 0.02 \\
FlowNetS & ClifFlowNetSS1 Laplacian & Sintel Final & 50 & 5.15 & 4.95 & 0.20 & 0.0004 \\
FlowNetS & ClifFlowNetSS1 Laplacian & Sintel Clean & 50 & 4.79 & 4.54 & 0.24 & 0.0000 \\
FlowNetS & ClifFlowNetSS1 Laplacian & KITTI & 13 & 24.47 & 23.85 & 0.62 & 0.17 \\
FlowNetS & ClifFlowNetSS1 Zeros & Sintel Final & 50 & 5.15 & 4.75 & 0.40 & 0.0000 \\
FlowNetS & ClifFlowNetSS1 Zeros & Sintel Clean & 50 & 4.79 & 4.62 & 0.16 & 0.0000 \\
FlowNetS & ClifFlowNetSS1 Zeros & KITTI & 13 & 24.47 & 24.05 & 0.42 & 0.45 \\
FlowNetS & ClifFlowNetSS1 Cl(1,1) & Sintel Final & 50 & 5.15 & 4.83 & 0.32 & 0.0000 \\
FlowNetS & ClifFlowNetSS1 Cl(1,1) & Sintel Clean & 50 & 4.79 & 4.63 & 0.16 & 0.0000 \\
FlowNetS & ClifFlowNetSS1 Cl(1,1) & KITTI & 13 & 24.47 & 24.71 & $-$0.24 & 0.68 \\
FlowNetC & ClifFlowNetCS & Sintel Final & 50 & 5.33 & 4.69 & 0.64 & 0.0000 \\
FlowNetC & ClifFlowNetCS & Sintel Clean & 50 & 4.69 & 4.12 & 0.56 & 0.0000 \\
FlowNetC & ClifFlowNetCS & FlyingChairs & 50 & 2.13 & 1.67 & 0.45 & 0.0000 \\
FlowNetC & ClifFlowNetCS & KITTI & 13 & 25.77 & 27.09 & $-$1.32 & 0.09 \\
\hline
\end{tabular}
\vspace{0.5em}
\caption{Statistical significance: Wilcoxon signed-rank test (two-sided) on per-sample EPE. \textbf{vanilla} vs \textbf{clifford}; \(n\) = number of samples; \textbf{diff} = mean(vanilla) $-$ mean(clifford); \textbf{p} = \(p\)-value.}
\label{tab:stats}
\end{table}

In summary, all comparisons are statistically significant (\(p \ll 0.01\)) on FlyingChairs, Sintel Clean, and Sintel Final: the Clifford variants improve over the vanilla baselines. On KITTI alone the differences are often not significant; the KITTI validation set is very small (\(n = 13\)), and it is difficult to train a model that generalizes well to this benchmark, so the gains from Clifford structure are less pronounced there.

\paragraph{Intra-Clifford comparisons on Sintel Final.}
We additionally performed paired Wilcoxon tests between selected Clifford variants on Sintel Final using the same fixed-order \(n=50\) validation batches (Table~\ref{tab:stats_intra_clifford}). The Magnitude variant is significantly worse than three alternatives that change only the pseudoscalar blade or the algebra signature: \textbf{Laplacian beats Magnitude} (by a small margin of \(\approx 0.06\) EPE, \(p \approx 0.03\)), \textbf{Cl(1,1) beats Cl(2,0)} (Magnitude uses signature \(g=(1,1)\equiv\textrm{Cl}(2,0)\); the alternative \(\textrm{Cl}(1,1)\) wins by \(\approx 0.18\) EPE, \(p \approx 0.04\)), and \textbf{Helicity beats Magnitude} by a much larger margin of \(\approx 0.52\) EPE with very strong significance \(p \approx 3.5\times10^{-10}\). The remaining two contrasts (Magnitude vs.\ correlation-augmented \textbf{ClifFlowNetCS}, and Helicity vs.\ Multiplicative Helicity) trend in favor of the second model on average but do not reach \(p<0.05\) on \(n=50\) batches, so we treat them as not statistically distinguishable in this protocol.

\begin{table}[h]
\centering
\scriptsize
\setlength{\tabcolsep}{3pt}
\renewcommand{\arraystretch}{1.05}
\resizebox{\linewidth}{!}{%
\begin{tabular}{lllrrrrr}
\hline
model A & model B & dataset & $n$ & mean\_A & mean\_B & diff (A$-$B) & $p$ \\
\hline
ClifFlowNetSS1 Magnitude & ClifFlowNetSS1 Laplacian    & Sintel Final & 50 & 5.02 & 4.95 & 0.06 & 0.031 \\
ClifFlowNetSS1 Magnitude & ClifFlowNetSS1 Cl(1,1)      & Sintel Final & 50 & 5.02 & 4.83 & 0.18 & 0.040 \\
ClifFlowNetSS1 Magnitude & ClifFlowNetCS               & Sintel Final & 50 & 5.02 & 4.69 & 0.32 & 0.253 \\
ClifFlowNetSS1 Magnitude & ClifFlowNetSS1 Helicity     & Sintel Final & 50 & 5.02 & 4.49 & 0.52 & $3.5\times10^{-10}$ \\
ClifFlowNetSS1 Helicity  & ClifFlowNetSS1 MultHelicity & Sintel Final & 50 & 4.49 & 4.76 & $-$0.27 & 0.226 \\
\hline
\end{tabular}%
}
\vspace{0.5em}
\caption{Intra-Clifford pairwise Wilcoxon signed-rank (two-sided) on Sintel Final, \(n=50\) paired validation batches. \textbf{diff (A$-$B)} \(= \mathrm{mean}(\mathrm{EPE}_A) - \mathrm{mean}(\mathrm{EPE}_B)\); positive means A is worse (higher EPE) than B on these batches.}
\label{tab:stats_intra_clifford}
\end{table}

\subsubsection{Input-blade stress test (MPI-Sintel Final)}
To verify that the ClifFlowNetSS1 + helicity pipeline actually exploits the non-scalar blades (Sobel \(\partial_x\), \(\partial_y\), and the pseudoscalar/helicity channel), we trained additional \textbf{stress-test} models on MPI-Sintel Final: during training and validation, selected blades were replaced by \emph{independent} normalized Gaussian noise (same spatial shape as the true feature), while the remaining blades kept their geometric content. The helicity baseline uses signature \(\textrm{Cl}(2,0)\) with \(g=(1,1)\) and full meaningful blades; all stress runs use the same architecture and schedule (300 epochs, same split as the main experiments). Best validation EPE (checkpoint metadata) is reported in Table~\ref{tab:rand_blade_best_epe}.

\begin{table}[h]
\centering
\small
\setlength{\tabcolsep}{5pt}
\begin{tabular}{lcc}
\hline
\textbf{Experiment} & \textbf{Randomized blades} & \textbf{Best val.\ EPE} \\
\hline
Helicity baseline & none & 5.292 \\
Signature \(\textrm{Cl}(0,2)\), \(g=(-1,-1)\) & none & 5.840 \\
Noise on blade~1 only & \(\{1\}\) & 5.542 \\
Noise on blade~2 only & \(\{2\}\) & 5.644 \\
Noise on blade~3 only & \(\{3\}\) & 5.656 \\
Noise on blades \(\{1,2\}\) & \(\{1,2\}\) & 5.719 \\
Noise on blades \(\{1,3\}\) & \(\{1,3\}\) & 5.571 \\
Noise on blades \(\{2,3\}\) & \(\{2,3\}\) & 5.622 \\
Noise on blades \(\{1,2,3\}\) & \(\{1,2,3\}\) & 5.565 \\
\hline
\end{tabular}
\vspace{0.5em}
\caption{MPI-Sintel Final: best validation EPE for ClifFlowNetSS1 under helicity input with blade-wise Gaussian noise ablations (indices 1--3 denote \(\partial_x\), \(\partial_y\), and pseudoscalar/helicity respectively). Rows with one noisy blade and \(Cl(0,2)\) come from the first training sweep; rows with two or three noisy blades from a second sweep (same baseline checkpoint).}
\label{tab:rand_blade_best_epe}
\end{table}

\paragraph{Wilcoxon vs.\ helicity baseline (paired batches).}
On the first \(n=50\) validation batches (fixed order, batch size~1), we compared per-batch EPE of each stress model to the helicity baseline (two-sided Wilcoxon signed-rank test on paired differences). Define \textbf{mean diff.}\ as mean batch-EPE(baseline) minus mean batch-EPE(candidate); \emph{negative} values mean the baseline has lower EPE (better predictions) than the stressed model. Tables~\ref{tab:rand_blade_wilcox_s1} and~\ref{tab:rand_blade_wilcox_s2} reproduce the outputs for the first sweep (signature and single-blade noise) and the second sweep (two- and three-blade noise), respectively. All listed \(p\)-values are \(\ll 0.01\): randomizing any one non-scalar blade or switching to \(\textrm{Cl}(0,2)\) significantly degrades accuracy relative to baseline, and the same holds when two or three blades are noised. Thus the model uses structured content in each of blades~1--3, not only in the pseudoscalar/helicity channel.

\begin{table}[h]
\centering
\small
\setlength{\tabcolsep}{5pt}
\begin{tabular}{lcr}
\hline
\textbf{vs.\ helicity baseline} & \textbf{mean diff.\ (base$-$other)} & \textbf{$p$ (Wilcoxon)} \\
\hline
Signature \(Cl(0,2)\), \(g=(-1,-1)\) & $-0.765$ & $1.8\times10^{-15}$ \\
Noise on blade~1 only (\(\{1\}\)) & $-0.277$ & $4.6\times10^{-7}$ \\
Noise on blade~2 only (\(\{2\}\)) & $-0.512$ & $1.9\times10^{-12}$ \\
Noise on blade~3 only (\(\{3\}\)) & $-0.530$ & $4.6\times10^{-8}$ \\
\hline
\end{tabular}
\vspace{0.5em}
\caption{MPI-Sintel Final, first stress sweep: Wilcoxon vs.\ helicity baseline on \(n=50\) paired validation batches (same protocol as in the analysis notebook, Sec.~7).}
\label{tab:rand_blade_wilcox_s1}
\end{table}

\begin{table}[h]
\centering
\small
\setlength{\tabcolsep}{5pt}
\begin{tabular}{lrr}
\hline
\textbf{vs.\ helicity baseline} & \textbf{mean diff.\ (base$-$other)} & \textbf{$p$ (Wilcoxon)} \\
\hline
Noise on blades \(\{1,2\}\) & $-0.524$ & $2.0\times10^{-10}$ \\
Noise on blades \(\{1,3\}\) & $-0.275$ & $7.5\times10^{-9}$ \\
Noise on blades \(\{2,3\}\) & $-0.516$ & $3.9\times10^{-8}$ \\
Noise on blades \(\{1,2,3\}\) & $-0.277$ & $2.1\times10^{-7}$ \\
\hline
\end{tabular}
\vspace{0.5em}
\caption{MPI-Sintel Final, second stress sweep: Wilcoxon vs.\ helicity baseline on the same \(n=50\) paired batches (Sec.~7 of the multi-blade notebook).}
\label{tab:rand_blade_wilcox_s2}
\end{table}

\paragraph{Incremental damage (paired Wilcoxon between stress runs).}
Table~\ref{tab:rand_blade_pairwise} reports mean paired differences in batch EPE (column \textbf{a} minus \textbf{b}) and two-sided \(p\)-values. Adding noise on a \emph{second} blade on top of an already noisy blade~1 is significant for the \(\{1,2\}\) vs.\ \(\{1\}\) comparison (\(p = 1.36\times10^{-4}\)) and for \(\{1,3\}\) vs.\ \(\{1\}\) (\(p = 0.011\)); adding the third blade on top of \(\{1,2\}\) (\(\{1,2,3\}\) vs.\ \(\{1,2\}\)) is also significant (\(p = 1.1\times10^{-3}\)). Several other planned contrasts (e.g.\ \(\{1,2\}\) vs.\ \(\{2\}\), or \(\{1,2,3\}\) vs.\ \(\{1,3\}\) / \(\{2,3\}\)) did not reach \(p<0.05\) in our run, so the \emph{extra} harm from randomizing additional blades beyond the first is not always detectable at this sample size. Overall, the dominant drop in accuracy occurs when the \emph{first} informative blade is replaced by noise; further randomizations tend to add smaller, and sometimes statistically indistinguishable, additional loss---consistent with the model having already lost most of the usable geometric signal.

\begin{table}[h]
\centering
\footnotesize
\setlength{\tabcolsep}{4pt}
\begin{tabular}{llrr}
\hline
\textbf{a} & \textbf{b} & \textbf{mean diff.\ (a$-$b)} & \textbf{$p$ (Wilcoxon)} \\
\hline
two blades \(\{1,2\}\) & one blade \(\{1\}\) & 0.226 & $1.36\times10^{-4}$ \\
two blades \(\{1,2\}\) & one blade \(\{2\}\) & $-0.016$ & 0.091 \\
two blades \(\{1,3\}\) & one blade \(\{1\}\) & $-0.017$ & 0.011 \\
two blades \(\{1,3\}\) & one blade \(\{3\}\) & $-0.243$ & 0.509 \\
two blades \(\{2,3\}\) & one blade \(\{2\}\) & $-0.017$ & 0.169 \\
two blades \(\{2,3\}\) & one blade \(\{3\}\) & $-0.003$ & 0.443 \\
three blades \(\{1,2,3\}\) & two blades \(\{1,2\}\) & $-0.240$ & $1.11\times10^{-3}$ \\
three blades \(\{1,2,3\}\) & two blades \(\{1,3\}\) & 0.002 & 0.103 \\
three blades \(\{1,2,3\}\) & two blades \(\{2,3\}\) & $-0.239$ & 0.572 \\
\hline
\end{tabular}
\vspace{0.5em}
\caption{MPI-Sintel Final: paired Wilcoxon on the same 50 batches as above. \textbf{mean diff.}\ is mean batch-EPE(model~\textbf{a}) minus mean batch-EPE(model~\textbf{b}); negative values mean \textbf{a} has lower mean EPE than \textbf{b} on these batches.}
\label{tab:rand_blade_pairwise}
\end{table}

\subsubsection{Visualizations}
\begin{figure}[h]
   \centering
   \includegraphics[width=\textwidth]{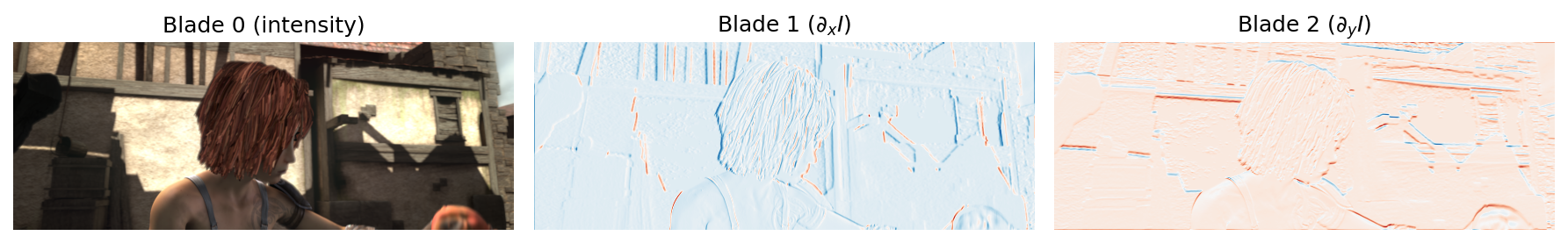}
   \caption{Blades 0--2 of the Clifford input on a Sintel Final frame. Blade~0: intensity. Blade~1: \(\partial_x I\) (Sobel in \(x\)), highlighting vertical edges. Blade~2: \(\partial_y I\) (Sobel in \(y\)), highlighting horizontal edges.}
   \label{fig:blades012}
\end{figure}

\begin{figure}[h]
   \centering
   \includegraphics[width=\textwidth]{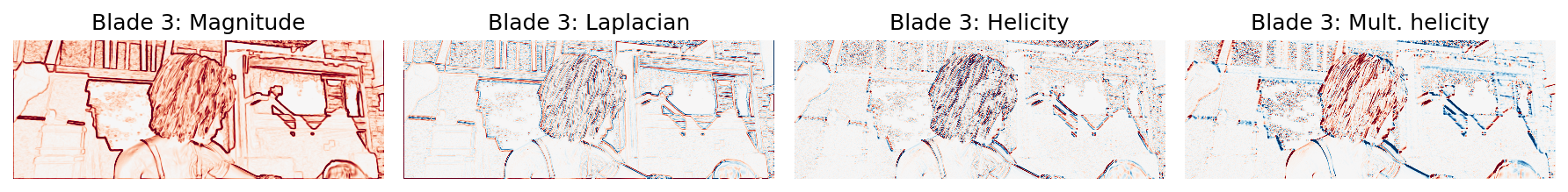}
   \caption{Variants of the pseudoscalar (3rd) blade on the same frame: gradient magnitude, Laplacian of intensity, and helicity (cross-wise combination).}
   \label{fig:blades3}
\end{figure}

\begin{figure}[h]
   \centering
   \includegraphics[width=\textwidth]{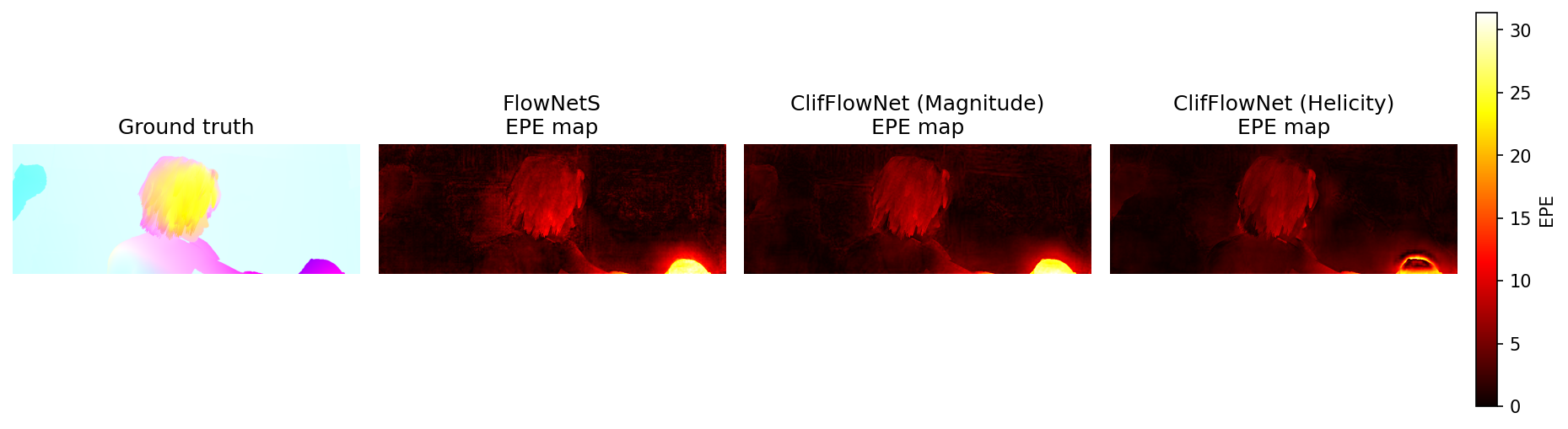}
   \caption{Per-pixel EPE heatmaps: ground truth flow and endpoint error for vanilla, magnitude, and helicity variants. The improvement along the lineup is visible as lower error (darker in the heatmap) for the helicity model.}
   \label{fig:epe_heatmaps}
\end{figure}

\begin{figure}[h]
   \centering
   \includegraphics[width=\textwidth]{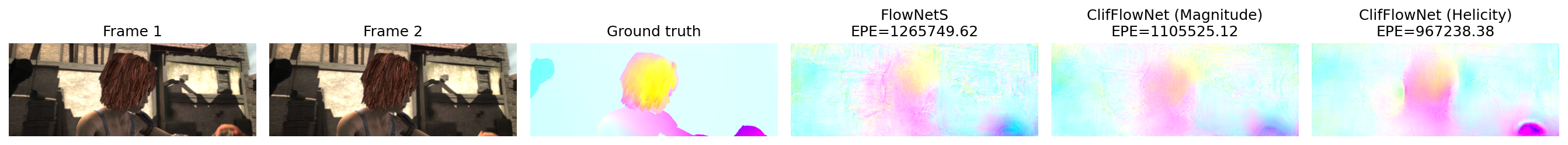}
   \caption{Single-sample flow comparison: ground truth and predictions by vanilla, magnitude, and helicity models. The Clifford (helicity) prediction aligns best with the ground truth.}
   \label{fig:flow_comparison}
\end{figure}

\begin{figure}[h]
   \centering
   \includegraphics[width=\textwidth]{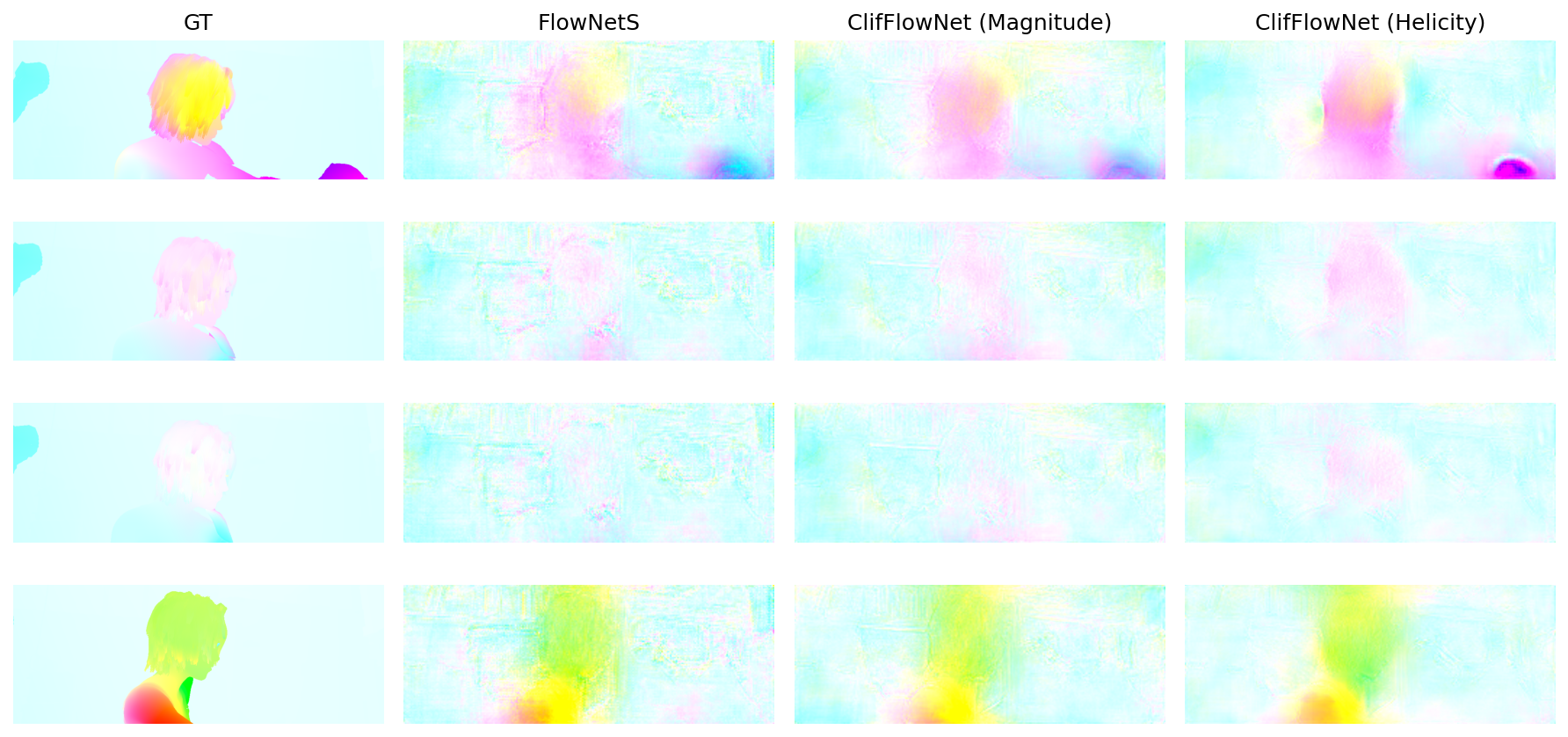}
   \caption{Grid of validation samples: ground truth and model predictions (vanilla, magnitude, helicity). The progression shows a clear improvement in flow quality for the Clifford variants.}
   \label{fig:flow_grid}
\end{figure}

Figures~\ref{fig:blades012}--\ref{fig:flow_grid} illustrate Clifford input channels and the qualitative improvement of the models. The first two figures show the blade decomposition on a frame from Sintel: blade~1 (gradient in \(x\)) highlights vertical edges of the image, and blade~2 (gradient in \(y\)) highlights horizontal edges; the pseudoscalar blade (Fig.~\ref{fig:blades3}) can be filled with magnitude, Laplacian, or helicity as in the method. The following figures show that the improvement in EPE along the lineup vanilla \(\to\) magnitude \(\to\) helicity is visible both in per-pixel error heatmaps and in the predicted flow fields.

\begin{figure}[h]
   \centering
   \includegraphics[width=\textwidth]{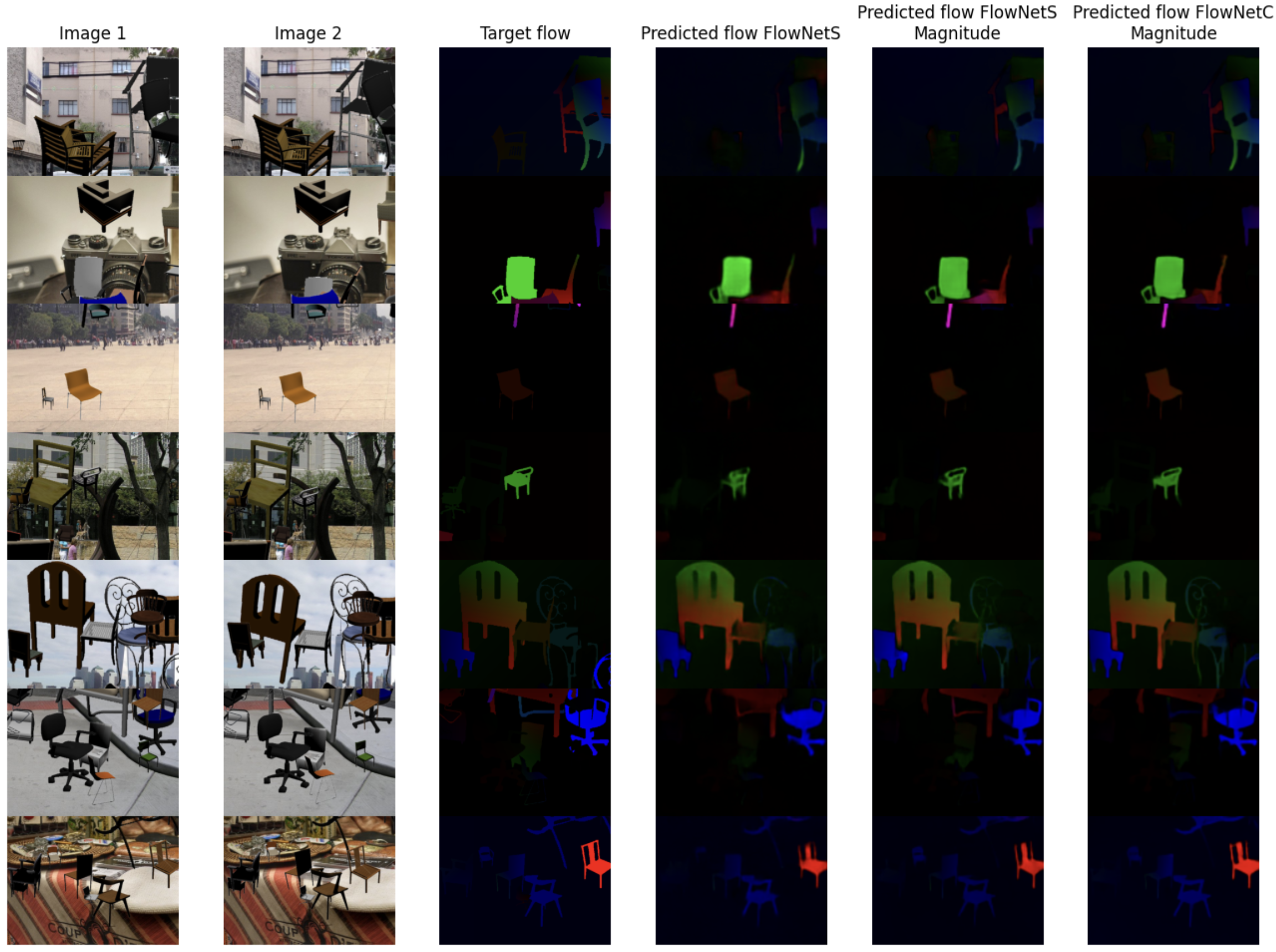}
   \caption{Samples from the FlyingChairs validation set. Clifford-enhanced models produce sharper flows and more accurate motion patterns.}
   \label{fig:chairs_eval}
\end{figure}

\begin{figure}[h]
    \centering
    \includegraphics[width=\textwidth]{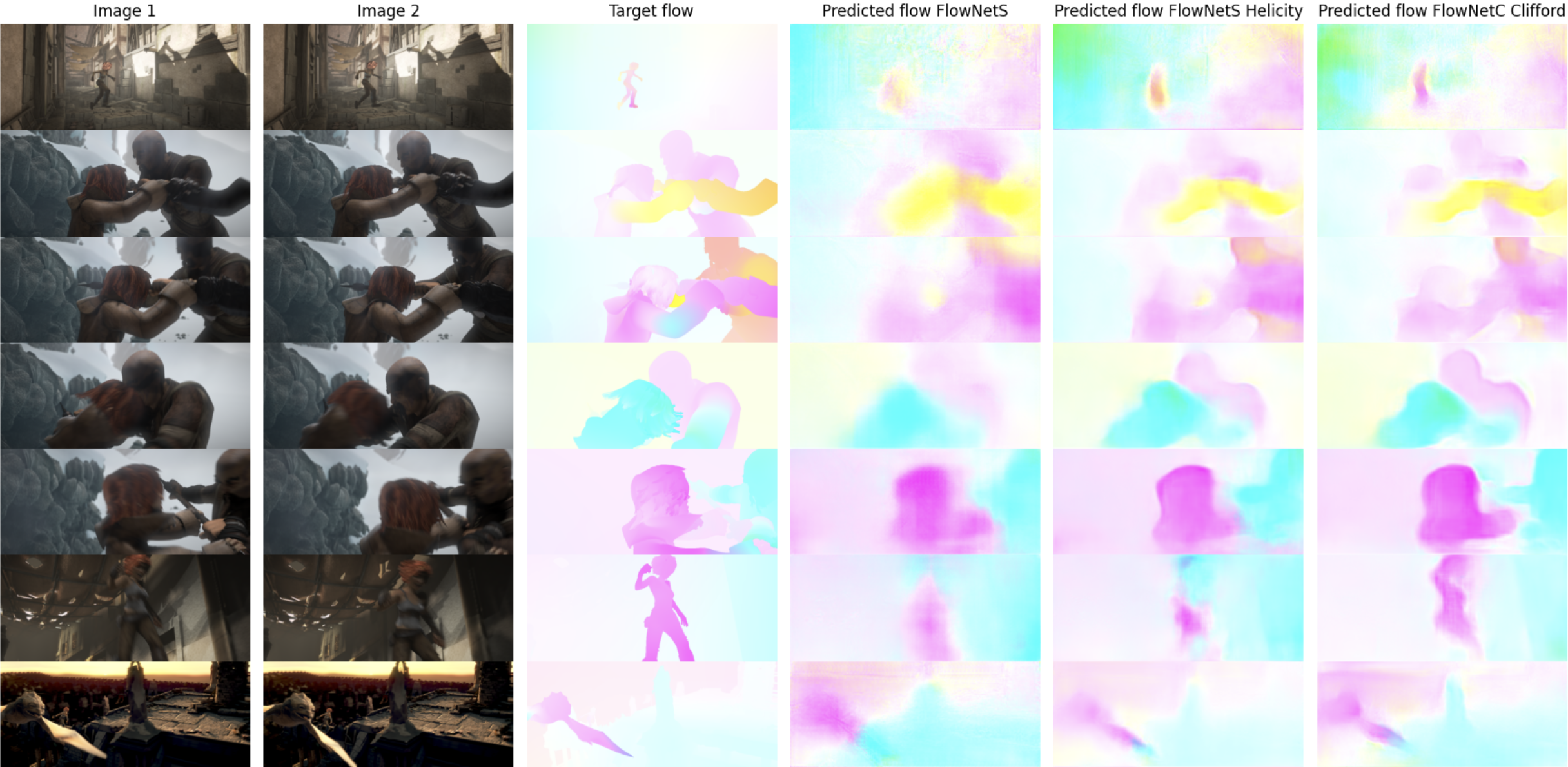}
    \caption{Qualitative comparison on the MPI-Sintel training set. Clifford-based models better preserve motion boundaries and object shapes.}
    \label{fig:sintel}
\end{figure}

Figures~\ref{fig:epe_heatmaps}--\ref{fig:flow_grid},~\ref{fig:chairs_eval} and~\ref{fig:sintel} show that Clifford modifications outperform baseline FlowNet not only quantitatively but also visually: ClifFlowNet demonstrates
\begin{itemize}
    \item sharper motion boundaries and better preservation of object contours,
    \item increased coherence in regions with complex motion or occlusion,
    \item reduced artifacts and more structured flow patterns.
\end{itemize}
These improvements are particularly noticeable on Sintel examples, where helicity-encoded and correlation-enhanced Clifford models closely match the ground truth flow. Overall our results support the hypothesis that incorporating such multivector structures leads to more accurate and smooth optical flow estimates.

Across all benchmarks, Clifford versions consistently outperform their vanilla FlowNetS and FlowNetC counterparts. On Sintel Final, our best-performing variant achieves an EPE of \textbf{5.29}, representing a noticeable improvement over both FlowNetS (\textbf{5.91}) and FlowNetC (\textbf{6.19}). Encoding helicity into the last (3rd, pseudoscalar) blade yielded the most accurate predictions, followed closely by correlation-augmented and signature $(1,1)$ variants (by default we've chosen Clifford signature $(2,0)$). These findings confirm that Clifford layers offer a robust framework for enhancing motion estimation in optical flow tasks.

\backmatter










\begin{appendices}

\section{Mathematical preliminaries}\label{secA1}

\subsection{Clifford Algebras}
Clifford Algebras, also known as geometric algebras, provide a unified framework for representing geometric transformations and relationships. They generalize complex numbers and quaternions, enabling the representation of scalars, vectors, and higher-dimensional entities within a single algebraic system.

\subsubsection{Definition and Basic Properties}
Consider the vector space \(\mathbb{R}^n\) with standard Euclidean scalar product \(\langle \cdot , \cdot \rangle\), with \( n = p + q \), where \( p \) and \( q \) are non-negative integers. A real Clifford algebra \( \textrm{Cl}_{p,q}(\mathbb{R}) \) is an associative algebra generated by \( p+q \) orthonormal basis elements \( e_1, \dots, e_{p+q} \) of \(\mathbb{R}^n\), with multiplication satisfying:
\begin{equation}
\begin{split}
&e_i^2 = +1  \quad \text{for} \quad 1 \leq i \leq p, \\
&e_j^2 = -1 \quad \text{for} \quad p < j \leq p+q, \\
&e_i e_j = -e_j e_i \quad \text{for} \quad i \neq j.
\end{split}
\end{equation}

The pair \( (p, q) \) is called the \textbf{signature} and defines a Clifford algebra \( \textrm{Cl}_{p,q}(\mathbb{R}) \), together with the basis elements that span the vector space \( G^{p+q} \) of \( \textrm{Cl}_{p,q}(\mathbb{R}) \). Vector spaces of Clifford algebras have scalar elements and vector elements, but also contain multivectors consisting of multiple basis elements of the generating vector space \( \mathbb{R}^n \), which can be interpreted as plane and volume segments.

\subsubsection{Examples of Clifford Algebras}
Exemplary low-dimensional Clifford algebras include:
\begin{itemize}
    \item \( \textrm{Cl}_{0,0}(\mathbb{R}) \): A one-dimensional algebra spanned by the basis elements \( \{1\} \) -- isomorphic to \( \mathbb{R} \), the field of reals.
    \item \( \textrm{Cl}_{0,1}(\mathbb{R}) \): A two-dimensional algebra with vector space \( G^1 \) spanned by \( \{1, e_1\} \), where the basis vector \( e_1 \) squares to \(-1\), making it isomorphic to \( \mathbb{C} \), the field of complex numbers.
    \item \( \textrm{Cl}_{0,2}(\mathbb{R}) \): A four-dimensional algebra with vector space \( G^2 \) spanned by \( \{1, e_1, e_2, e_1e_2\} \), where \( e_1, e_2, e_1e_2 \) all square to \(-1\) and anti-commute. Thus, \( \textrm{Cl}_{0,2}(\mathbb{R}) \) is isomorphic to the quaternions \( \mathbb{H} \).
\end{itemize}

\subsubsection{Multivector Structure and Operations}
The elements of a Clifford algebra are called \textbf{multivectors}, containing different kinds of subspaces, such as scalars, vectors, bivectors, and \( k \)-vectors. The basis element with the highest grade is called the \textbf{pseudoscalar}, which in \( \mathbb{R}^2 \) corresponds to the bivector \( e_1 e_2 \), and in \( \mathbb{R}^3 \) to the trivector \( e_1 e_2 e_3 \).

\textbf{Geometric Product}: The fundamental operation in Clifford algebras is the geometric product, a bilinear operation on multivectors. For arbitrary multivectors \( a, b, c \in G^{p+q} \) and scalar \( \lambda \), the geometric product satisfies:
\begin{itemize}
    \item Closure: \( ab \in G^{p+q} \),
    \item Associativity: \( (ab)c = a(bc) \),
    \item Commutative scalar multiplication: \( \lambda a = a \lambda \),
    \item Distributivity over addition: \( a(b+c) = ab + ac \).
\end{itemize}
Geometric product is generally non-commutative, \( ab \neq ba \).

\subsubsection{Clifford Algebra \( \textrm{Cl}_{2,0}(\mathbb{R}) \) and \( \textrm{Cl}_{0,2}(\mathbb{R}) \)}
The 4-dimensional vector spaces of these Clifford algebras have the basis vectors \( \{1, e_1, e_2, e_1e_2\} \), where:
\begin{itemize}
    \item In \( \textrm{Cl}_{2,0}(\mathbb{R}) \), \( e_1^2 = e_2^2 = +1 \).
    \item In \( \textrm{Cl}_{0,2}(\mathbb{R}) \), \( e_1^2 = e_2^2 = -1 \).
\end{itemize}

For \( \textrm{Cl}_{2,0}(\mathbb{R}) \), the geometric product of two multivectors \( a = a_0 + a_1 e_1 + a_2 e_2 + a_{12} e_1 e_2 \) and \( b = b_0 + b_1 e_1 + b_2 e_2 + b_{12} e_1 e_2 \) is given by:
\begin{equation}
\begin{split}
ab = &(a_0 b_0 + a_1 b_1 + a_2 b_2 - a_{12} b_{12})\,1 +\\ &+(a_0 b_1 + a_1 b_0 - a_2 b_{12} + a_{12} b_2)\,e_1 +\\
&~+(a_0 b_2 + a_2 b_0 + a_{12} b_1 - a_1 b_{12})\,e_2 +\\ 
&~~+(a_0 b_{12} + a_{12} b_0 - a_1 b_2 + a_2 b_1)\,e_1 e_2.
\end{split}
\end{equation}

\subsubsection{Duality and Interpretation}
Clifford algebras provide a natural way to express geometric relationships. For example, in \( \mathbb{R}^2 \), the dual of the scalar is the bivector, and in \( \mathbb{R}^3 \), the dual of the scalar is the trivector. The geometric product allows for the representation of transformations, such as rotations, via rotors.

For Clifford algebra \( \textrm{Cl}_{0,2}(\mathbb{R}) \), the basis elements obey:
\begin{equation}
i_2 = e_1 e_2 = (e_1, e_2) = e_1 \wedge e_2 = - e_2 \wedge e_1 = - e_2 e_1.
\end{equation}
Since \( i_2^2 = -1 \), this represents a geometric \( \sqrt{-1} \), demonstrating a direct link to the complex number system.

The Clifford algebra \( \textrm{Cl}_{0,2}(\mathbb{R}) \) is isomorphic to the quaternions \( \mathbb{H} \), which are commonly written as \( a + b\hat{i} + c\hat{j} + d\hat{k} \). This algebra provides a powerful mathematical structure for handling geometric transformations in physics and computer vision, including optical flow estimation.

\subsection{Clifford Neural Layers}
Building upon the principles of Clifford algebras, Clifford Neural Layers \citep{brandstetter2022clifford} extend traditional NN operations to process multivector inputs. This extension allows neural networks to inherently handle complex geometric transformations, offering several advantages:
\begin{itemize}
    \item \textbf{Expressiveness:} The ability to represent and learn intricate geometric relationships within data.
    \item \textbf{Equivariance:} Preservation of geometric properties under transformations, leading to more robust learning and generalization.
    \item \textbf{Compactness:} Efficient representation of multidimensional data, reducing the need for extensive parameters.
\end{itemize}
These characteristics make Clifford Neural Layers a promising approach for tasks involving spatial transformations and multidimensional data, such as optical flow estimation.

\subsubsection{Clifford Convolutional Layers}
Regular convolutional neural network (CNN) layers take as input feature maps \( f: \mathbb{Z}^2 \to \mathbb{R}^{c_{in}} \) and convolve them with a set of \( c_{out} \) filters \( \{w^i\}^{c_{out}}_{i=1} \), where \( w^i: \mathbb{Z}^2 \to \mathbb{R}^{c_{in}} \):
\begin{equation}
\begin{split}
[f * w^i](x) = &\textstyle\sum_{y \in \mathbb{Z}^2} \langle f(y), w^i(y - x) \rangle =\\&= \textstyle\sum_{y \in \mathbb{Z}^2} \sum_{j=1}^{c_{in}} f^j(y) w^{i,j}(y - x),
\end{split}
\end{equation}
which can be interpreted as an inner product of input feature maps with the corresponding filters at every point \( y \in \mathbb{Z}^2 \). By applying \( c_{out} \) filters, the output feature maps can be interpreted as \( c_{out} \)-dimensional feature vectors at every point.

To extend CNN layers to Clifford algebras, one replaces the element-wise product of scalars \( f^j(y) w^{i,j}(y-x) \) with the geometric product of multivector inputs and multivector filters \( f^j(y) w^{i,j}(y - x) \), incorporating the algebraic structure of CA. The modified convolution operation is:
\begin{equation}
[f \star w^i](x) = \sum_{y \in \mathbb{Z}^2} \sum_{j=1}^{c_{in}} f^j(y) w^{i,j}(y - x),
\end{equation}
where \( f^j w^{i,j} : G^2 \times G^2 \to G^2 \), ensuring that the geometric product results in a new multivector rather than a scalar.

\subsubsection{Rotational Clifford CNN Layers}
An alternative parameterization of Clifford CNN layers leverages the isomorphism of \( \textrm{Cl}_{0,2}(\mathbb{R}) \) to quaternions. Since a quaternion rotation can be realized via a matrix multiplication, we represent feature maps and filters as quaternion-valued functions:
\begin{equation}
\begin{split}
f^j = &f^j_0 + f^j_1 i + f^j_2 j + f^j_3 k,\\&w^{i,j} = w^{i,j}_0 + w^{i,j}_1 i + w^{i,j}_2 j + w^{i,j}_3 k.
\end{split}
\end{equation}

We introduce a composite operation that results in a scalar quantity and a quaternion rotation. The latter only affects the vector part of \( f^j \) and uses rotation expansion coefficients. The rotation transformation is algebraically manipulated as:
\begin{equation}
R^{i,j} f^j = w^{i,j} f^j (w^{i,j})^{-1},
\end{equation}
where \( R^{i,j} \) is built from the elements of \( w^{i,j} \) in the quaternion representation. This transformation ensures that the convolution layer maintains rotational equivariance.

\subsubsection{Clifford Fourier Layers}
The Clifford Fourier transform extends classical Fourier transforms to multivector fields. The discrete Fourier transform of an \( n \)-dimensional complex signal \( f(x) \) is given by:
\begin{equation}
\begin{split}
&\mathcal{F}\{f\}(\xi_1, \dots, \xi_n) = \\
&=\sum_{m_1=0}^{M_1}\!\dots\!\sum_{m_n=0}^{M_n}\!f(m_1,\!\dots,\!m_n) \,e^{-2\pi i \left( \tfrac{m_1 \xi_1}{M_1} + \dots + \tfrac{m_n \xi_n}{M_n} \right)}.
\end{split}
\end{equation}
Applying the Clifford Fourier transform to multivector-valued functions leads to a decomposition into scalar and vector components, allowing for more flexible and robust feature extraction
\begin{equation}
\mathcal{F}f(\xi) = \frac{1}{2\pi} \int_{\mathbb{R}^2} f(x) e^{-2\pi i \langle \xi, x \rangle} dx, \quad \forall \xi \in \mathbb{R}^2.
\end{equation}

This results in a decomposition where scalar/vector and bivector components are processed separately, leveraging CA structure for improved feature representation.

Clifford convolutions exhibit \textbf{equivariance under translation} of multivector inputs, a property also verified for rotational Clifford CNN layers. These make Clifford Neural Layers particularly effective for capturing geometric transformations in applications such as \textbf{optical flow estimation}.

\subsection{Helicity and the Pseudoscalar Blade}
\label{app:helicity}
We justify the choice of the cross-wise combination \((f_{\mathrm{NW}}+f_{\mathrm{SE}})-(f_{\mathrm{NE}}+f_{\mathrm{SW}})\) as the content of the third (pseudoscalar) blade by showing that it coincides with a discrete mixed derivative and shares key properties with the notion of helicity in fluid dynamics.

\subsubsection{Discrete grid and the mixed derivative}
Consider a smooth scalar field \(f(x,y)\) (e.g.\ intensity) on the plane. Place a square cell with vertices SW, SE, NW, NE at positions \((x,y)\), \((x+\Delta x, y)\), \((x, y+\Delta y)\), \((x+\Delta x, y+\Delta y)\) respectively. By Taylor expansion around the cell center, one has
\begin{equation}
f_{\mathrm{NW}} + f_{\mathrm{SE}} = 2f_c + \Delta x\,\Delta y\;\frac{\partial^2 f}{\partial x\,\partial y} + O(\Delta^3),
\end{equation}
\begin{equation}
f_{\mathrm{NE}} + f_{\mathrm{SW}} = 2f_c - \Delta x\,\Delta y\;\frac{\partial^2 f}{\partial x\,\partial y} + O(\Delta^3).
\end{equation}
so that
\begin{equation}
(f_{\mathrm{NW}}+f_{\mathrm{SE}}) - (f_{\mathrm{NE}}+f_{\mathrm{SW}}) = 2\,\Delta x\,\Delta y\;\frac{\partial^2 f}{\partial x\,\partial y} + O(\Delta^3).
\end{equation}
Thus, up to normalization and higher-order terms, our helicity blade is the \textbf{mixed second derivative} \(\partial_x\partial_y f\) of the intensity. The mixed derivative is a natural quantity associated with the 2D cell: it changes sign under reflection of either axis (\(x\mapsto -x\) or \(y\mapsto -y\)), hence behaves as a \textbf{pseudoscalar}. No other second derivative (e.g.\ Laplacian \(\nabla^2 f\)) has this property in 2D, which is why the cross-wise combination is the appropriate discrete pseudoscalar on the grid.

\subsubsection{Connection to hydrodynamical helicity}
In three dimensions, \textbf{hydrodynamical helicity} is defined as \(H = \mathbf{v}\cdot(\nabla\times\mathbf{v})\), the scalar product of the velocity field with its curl; it measures the degree of ``helical'' motion and is conserved in barotropic inviscid flow. In 2D, the curl of a vector field \(\mathbf{v}=(v_x,v_y)\) is a scalar (the vorticity), \(\omega = \partial_x v_y - \partial_y v_x\), which also changes sign under reflection of either axis and is naturally associated with the 2D cell. Our quantity \(\partial_x\partial_y f\) is not the vorticity of the gradient field (the gradient has zero curl); rather, it is the \textbf{cross-derivative of the scalar} \(f\). It can nevertheless be interpreted in a similar spirit: just as vorticity measures local rotation of the flow, the mixed derivative measures a kind of ``twist'' or correlation between variations in \(x\) and \(y\). Moreover, \((f_{\mathrm{NW}}+f_{\mathrm{SE}})-(f_{\mathrm{NE}}+f_{\mathrm{SW}})\) can be viewed as a \textbf{discrete circulation} of the intensity along the contour of the cell (e.g.\ summing signed differences along a closed path). If intensity increases monotonically when traversing the cell in a fixed sense, this circulation has a definite sign, analogous to the sign of helicity in helical flow. We therefore refer to this encoding as ``helicity'' and use it as the geometric choice for the pseudoscalar blade.

\subsubsection{Multiplicative variant}
The variant \((f_{\mathrm{NW}}\cdot f_{\mathrm{SE}})-(f_{\mathrm{NE}}\cdot f_{\mathrm{SW}})\) replaces sums by products. It is nonlinear in the intensity and does not approximate a derivative; products of the field at different points appear in correlation functions (e.g.\ in lattice field theory). We include it experimentally as an alternative encoding of the cell; it is not a pseudoscalar in the strict sense but still carries cross-wise, cell-centered information.

\subsection{Optical Flow Estimation}
Optical flow refers to the apparent motion of objects within a visual scene, as observed through changes in image intensity over time. Estimating optical flow involves determining the displacement vector field that represents the motion of each pixel between consecutive frames.

\subsubsection{Motion and Optical Flow}
Motion is an intrinsic property of the world and a fundamental component of visual perception. It supports various visual tasks such as 3D shape reconstruction, perceptual organization, object recognition, and scene understanding. Optical flow estimation aims to approximate the underlying motion field based on time-varying image intensity. 

For general image sequences of 3D scenes, objects and the camera may be in motion. Each point on a 3D surface moves along a 3D path \( \mathbf{X}(t) \). When projected onto the 2D image plane, this results in a 2D trajectory:
\begin{equation}
\mathbf{x}(t) = (x(t), y(t))^T
\end{equation}
The instantaneous motion direction is given by the velocity:
\begin{equation}
\frac{d \mathbf{x}(t)}{dt}
\end{equation}

This projected 2D velocity field is commonly referred to as the \textbf{2D motion field}. The goal of optical flow estimation is to compute an approximation to this motion field from variations in image intensity over time. Several methods have been proposed, including correlation-based approaches, block-matching, feature tracking, and energy-based methods. However, gradient-based techniques are particularly effective for estimating optical flow from local changes in intensity.

\subsubsection{Gradient-Based Estimation}
A common assumption in optical flow estimation is \textbf{brightness constancy}, which states that the intensity of a pixel remains unchanged between consecutive frames:
\begin{equation}
I(\mathbf{x}, t) = I(\mathbf{x} + \mathbf{u}, t+1)
\end{equation}
where \( I(\mathbf{x}, t) \) represents the image intensity at position \( \mathbf{x} = (x, y)^T \) at time \( t \), and \( \mathbf{u} = (u_1, u_2)^T \) denotes 2D velocity.

This assumption rarely holds exactly in real-world scenarios due to factors like changing illumination, occlusions, and non-Lambertian surfaces. However, it provides a useful first-order approximation.

To derive an optical flow estimator, we consider a 1D case where an image signal \( f_1(x) \) is translated by a displacement \( d \), resulting in \( f_2(x) = f_1(x-d) \). Using a first-order Taylor expansion:
\begin{equation}
f_1(x - d) \approx f_1(x) - d f_1'(x) + O(d^2 f_1'')
\end{equation}
where \( f_1' \) is the derivative \( df_1(x)/dx \). Ignoring higher-order terms, the difference between two signals at the same location \( x \) can be written as:
\begin{equation}
f_1(x) - f_2(x) \approx d f_1'(x).
\end{equation}
Solving for \( d \), one obtains:
\begin{equation}
\hat{d} = \frac{f_1(x) - f_2(x)}{f_1'(x)}
\end{equation}
an estimate of displacement.

\subsubsection{2D Optical Flow Constraint}
Extending the 1D case to 2D, we assume that a displaced image region is well-approximated by a first-order Taylor expansion:
\begin{equation}
I(\mathbf{x} + \mathbf{u}, t+1) \approx I(\mathbf{x}, t) + \mathbf{u} \cdot \nabla I(\mathbf{x}, t) + I_t(\mathbf{x}, t),
\end{equation}
where:
\begin{itemize}
    \item \( \nabla I = (I_x, I_y) \) -- the spatial gradient of image intensity,
    \item \( I_t \) -- the temporal derivative of the image intensity,
    \item \( \mathbf{u} = (u_1, u_2)^T \) is the optical flow vector.
\end{itemize}

Neglecting higher-order terms and substituting into the brightness constancy equation, we obtain the \textbf{optical flow constraint equation}:
\begin{equation}
\nabla I(\mathbf{x}, t) \cdot \mathbf{u} + I_t(\mathbf{x}, t) = 0
\end{equation}
This equation relates the optical flow velocity \( \mathbf{u} \) to the space-time image derivatives. It is often referred to as the \textbf{gradient constraint equation}.

\subsubsection{Intensity Conservation}
Tracking points of constant brightness can also be viewed as estimating the 2D path \( \mathbf{x}(t) \) where intensity remains conserved:
\begin{equation}
I(\mathbf{x}(t), t) = c.
\end{equation}
Differentiating with respect to time:
\begin{equation}
\frac{d}{dt} I(\mathbf{x}(t), t) = 0
\end{equation}
Expanding using the chain rule:
\begin{equation}
\frac{d}{dt} I(\mathbf{x}(t), t) = \frac{\partial I}{\partial x} \frac{dx}{dt} + \frac{\partial I}{\partial y} \frac{dy}{dt} + \frac{\partial I}{\partial t} \frac{dt}{dt}
\end{equation}
Since \( \frac{dx}{dt} \) and \( \frac{dy}{dt} \) correspond to the optical flow components \( u_1, u_2 \), we rewrite the equation as:
\begin{equation}
\nabla I \cdot \mathbf{u} + I_t = 0
\end{equation}
which is identical to the \textbf{gradient constraint equation}.

This constraint is fundamental to optical flow estimation, as it provides a linear relationship between the spatial and temporal derivatives of image intensity and the motion vector \( \mathbf{u} \). However, since this equation has two unknowns (\( u_1, u_2 \)) but only one equation, additional constraints or regularization techniques are required to fully determine the optical flow field.

%





\end{appendices}


\bibliography{BIBLIOGRAPHY}

\end{document}